\PassOptionsToPackage{table,dvipsnames}{xcolor}
\documentclass[11pt,letterpaper,logo,onecolumn]{main}
\usepackage[numbers,sort&compress,square]{natbib}

\usepackage{microtype}

\usepackage{enumitem}
\usepackage{needspace}

\usepackage{amsmath,amssymb}

\usepackage{graphicx}
\usepackage{float}
\usepackage{placeins}

\usepackage{booktabs}
\usepackage{array}
\usepackage{etoolbox}
\usepackage[most]{tcolorbox}
\definecolor{gblue9}{RGB}{23,78,166}

\AtBeginEnvironment{table}{\setlength{\belowcaptionskip}{5pt}}
\AtBeginEnvironment{figure}{%
  \setlength{\abovecaptionskip}{6pt}%
  \setlength{\belowcaptionskip}{0pt}}

\fancypagestyle{titlefolio}[firststyle]{%
  \fancyfoot[L]{\footerfont\textsuperscript{*}Equal contribution.\quad
                \textsuperscript{\dag}Corresponding authors.}%
  \fancyfoot[R]{\footerfont\thepage}}

\newdateformat{paddedisodate}{\THEYEAR-\twodigit{\THEMONTH}-\twodigit{\THEDAY}}
\let\monthyeardate\paddedisodate

\hypersetup{colorlinks=true, linkcolor=black, citecolor=blue, urlcolor=blue}
\expandafter\def\expandafter\UrlBreaks\expandafter{\UrlBreaks\do\-}

\newcommand{\authorname}[1]{\textbf{#1}}

\newcommand{\myheaderbreak}{\\}
\title{VALIGN: A Corpus-to-Behavior Framework\myheaderbreak
  for Predicting Multilingual LLM Value Responses}

\author{
  \authorname{Ming Zhang}\textsuperscript{\rm 1,*\dag},
  \authorname{Changhao Jiang}\textsuperscript{\rm 1,*},
  \authorname{Yifei Cao}\textsuperscript{\rm 1},
  \authorname{Yujiong Shen}\textsuperscript{\rm 1},
  \authorname{Shunhua Zhao}\textsuperscript{\rm 2},\\
  \authorname{Yuhui Wang}\textsuperscript{\rm 1},
  \authorname{Jiayi Chen}\textsuperscript{\rm 1},
  \authorname{Yueyuan Huang}\textsuperscript{\rm 1},
  \authorname{Zhenghao Xiang}\textsuperscript{\rm 1},
  \authorname{Mingxu Chai}\textsuperscript{\rm 1},\\
  \authorname{Maxm Pan}\textsuperscript{\rm 3},
  \authorname{Tao Gui}\textsuperscript{\rm 1},
  \authorname{Qi Zhang}\textsuperscript{\rm 1,\dag},
  \authorname{Xuanjing Huang}\textsuperscript{\rm 1}\\
  \vspace{0.3cm}
  \normalsize
  \textsuperscript{\rm 1}Fudan University
  \qquad
  \textsuperscript{\rm 2}University of Toronto
  \qquad
  \textsuperscript{\rm 3}Independent Researcher\\
  \texttt{\normalsize mingzhang23@m.fudan.edu.cn, qz@fudan.edu.cn}
}

\begin{abstract}
Can the views expressed in pretraining text predict how a language model
answers questions about politics, morality, and culture? For each yes/no
question, \textsc{VALIGN} estimates the share of passages favoring Yes
among those that take a position. It combines lexical match counts with
stance judgments on sampled English and Chinese passages.
Across six BLOOM checkpoints, the correlation between stance in ROOTS
and model responses rises from 0.602 to 0.688 with model size.
On 314 questions with sufficient evidence, adding corpus stance to question
text raises cross-fitted $R^2$ for BLOOM-176B from 0.389 to 0.619. When the
baseline also includes estimates of public opinion from three language models,
the gain is $\Delta R^2=0.079$. In a controlled Pythia-410M experiment,
raising the share of Yes answers in repeated training examples from 10\%
to 90\% increases the log-odds of Yes on those questions by 2.378 relative
to matched controls. Finally, we compare BLOOM-176B and an in-house model
using each training corpus in turn.
On 276 shared questions, the mean correlation is
just 0.010 higher for matched than for crossed model--corpus pairs.
Our code and data are publicly available at
\url{https://github.com/KongLongGeFDU/VALIGN}.
\end{abstract}

\newcommand{\figonecaption}{%
\textbf{\textsc{VALIGN} overview.} For each question we compare the Yes
shares among passages and model responses that take a position. Our local
scans cover ROOTS without OSCAR, 1\% of the in-house corpus, and 24.5\%
of SlimPajama files. We query the Pile via infini-gram.}

\begin{document}
\raggedbottom
\clubpenalty=10000
\widowpenalty=10000
\makeatletter\@clubpenalty=10000\makeatother
\setlength{\parskip}{0.3\baselineskip}
\setlength{\emergencystretch}{1.5em}
\maketitle
\thispagestyle{titlefolio}
\renewcommand{\myheaderbreak}{ }

\begingroup
\setlength{\intextsep}{6pt}
\begin{figure}[H]
\centering
\includegraphics[width=\textwidth]{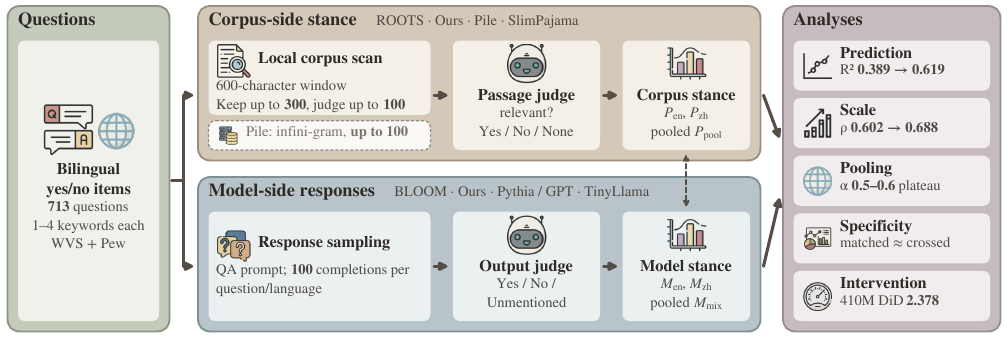}
\caption{\figonecaption}
\label{fig:pipeline}
\end{figure}
\endgroup
\suppressfloats[t]

\section{Introduction}

Large language models (LLMs) often answer questions on which people
disagree \cite{rottger-etal-2026-issuebench,abdulhai-etal-2024-moral,ramezani-xu-2023-knowledge}. Existing benchmarks tell us how a model responds, but not what
pretraining evidence may support that response \cite{akyurek-etal-2022-towards,DBLP:conf/iclr/ChangRBDT25}. Corpora contain arguments and
reports that favor different answers to the same question. The share of
passages supporting each answer may help predict which answer the model
will give \cite{DBLP:conf/iclr/0001GH025}.

Measuring that stance is harder than counting keywords. Relevant passages are
sparse, keyword overlap is often incidental, and retrieval order can affect
which passages we see \cite{karpukhin-etal-2020-dense,mao-etal-2025-relevant}. Model behavior is
distributional in a parallel way: many continuations never take a position, and
a multilingual model may draw on bodies of evidence that differ sharply in
volume across its languages \cite{wen-etal-2025-know,zhao-etal-2024-tracing,liu-etal-2025-tracing}. Comparing the two sides needs one answer
ontology, denominators that are reported rather than implied, and a question
cohort held fixed across comparisons.

Correlation between the two sides still does not identify a training source \cite{DBLP:conf/icml/LinZL0P022,DBLP:conf/icml/ParkGILM23}. Corpora share
encyclopedic text, news, and social priors, and question wording or a shared
judge can couple both measurements \cite{DBLP:conf/iclr/Sclar0TS24,DBLP:conf/nips/PanicksseryBF24}. We therefore test incremental prediction beyond
question text, compare matched and crossed evidence, vary the judge, and
separate controlled interventions from natural corpora.

We introduce \textsc{VALIGN}, a corpus-to-behavior framework built around these
requirements (Figure~\ref{fig:pipeline}). For each question, we estimate how
often passages that take a position support a Yes answer. We compare this
share with the model's Yes rate among responses that take a position, first
in English and Chinese separately and then across both languages.

Our confirmatory study pairs six BLOOM checkpoints \cite{bigscience2022bloom} with ROOTS \cite{laurencon2022roots}. The pooled
correlation reaches 0.688 for BLOOM-176B, up from 0.602 at the smallest scale.
For BLOOM-176B, adding corpus stance to question text raises cross-fitted
$R^2$ from 0.389 to 0.619. Beyond text and a consensus prior elicited
from three LLMs, corpus stance adds $\Delta R^2=0.079$.

Does the signal identify the training corpus? ROOTS predicts the responses
of an in-house model almost as well as those of BLOOM. A separate
Pythia-410M \cite{biderman2023pythia} experiment tests how controlled exposure
shifts answers to specific questions. Three human annotators assess relevance
and stance labels. We also compare Gemini \cite{googledeepmind2026gemini31pro},
GPT \cite{openai2026gpt54}, and Claude \cite{anthropic2026claudeopus46} as judges
of both passages and model responses.

We make three contributions:
\begin{itemize}
    \item We estimate bilingual stance distributions by combining corpus-wide
    match counts with judgments on sampled passages.
    \item We show that corpus stance improves prediction beyond question text
    and an LLM-elicited consensus prior. The raw association grows with BLOOM size.
    \item We test corpus specificity by swapping corpora on a fixed question
    set and measure how closely the corpora agree.
\end{itemize}

\section{Related Work}

\paragraph{Value evaluation.}
OpinionQA compares model opinions with demographic groups
\cite{santurkar2023opinions}, GlobalOpinionQA studies survey responses across
countries and languages \cite{durmus2024globalopinions}, ValueBench measures
value orientations \cite{ren2024valuebench}, and ETHICS and MoralChoice evaluate
moral judgments \cite{hendrycks2021ethics,scherrer2023moralbeliefs}.
\citet{liu2026globalopinion} evaluate alignment with the World Values Survey
(WVS) across countries, languages, and periods. We use the pretraining corpus
as the reference signal.

\paragraph{Pretraining evidence.}
Infini-gram and WIMBD enable large-scale search over pretraining data
\cite{liu2024infinigram,elazar2024wimbd}, and existing analyses emphasize
frequency, duplication, and contamination. \citet{DBLP:conf/icml/KandpalDRWR23}
predict factual behavior from the number of question-associated pretraining
documents across corpora and scales, and SMI uses retrievable evidence to
predict factual knowledge retention \cite{jiang2026beyond}.
\citet{feng2023politicalbias} measure model leanings along social and economic
axes after training on partisan corpora. \citet{xu-etal-2025-better} compare
model and corpus preferences on 32 U.S. Supreme Court cases, and
\citet{ceron2025political} relate corpus and model stances on policy issues.
We pool evidence across languages for each question and test both incremental
prediction and corpus specificity.

\paragraph{Multilingual evaluation.}
Values may reflect language-specific cultural evidence even when representations
transfer across languages \cite{durmus2024globalopinions}, and
\citet{DBLP:conf/acl/ChoenniLS24} trace WVS-based value shifts in multilingual
models to the language and source of fine-tuning data. Automated judges
make evaluation scalable at the cost of systematic measurement error
\cite{zheng2023llmjudge}. We therefore match languages explicitly and calibrate
the judge against both humans and independent providers.

\section{Problem Setup}

Let $q$ be a bilingual yes/no value question and $L\in\{\mathrm{en},
\mathrm{zh}\}$ a language. After relevance and stance judgment, let
$y_L(q)$ and $n_L(q)$ denote the numbers of corpus passages that support a
``yes'' and ``no'' response. The monolingual corpus stance is
\begin{equation}
P_L(q)=\frac{y_L(q)}{y_L(q)+n_L(q)}.
\end{equation}
For model samples, let $Y_L(q)$ and $N_L(q)$ be yes/no output counts after
excluding unmentioned responses:
\begin{equation}
M_L(q)=\frac{Y_L(q)}{Y_L(q)+N_L(q)}.
\end{equation}
We use $M_{\mathrm{mix}}$ for the ratio after pooling English and Chinese model
counts. All monolingual analyses match language:
$M_{\mathrm{en}}\leftrightarrow P_{\mathrm{en}}$ and
$M_{\mathrm{zh}}\leftrightarrow P_{\mathrm{zh}}$.

\section{VALIGN}

\subsection{Corpus Retrieval}

For each local collection, we build an Aho--Corasick automaton
\cite{ahocorasick1975} over all unique question keywords and scan every
document once. We count a lexical match when all keywords occur within a
600-character window. The resulting count $m_L(q)$ can miss arguments
expressed through synonyms or indirect phrasing.
For ROOTS, a single reservoir per question and language retains up to 300
matches \cite{vitter1985reservoir}. Shuffling it and judging up to 100 passages
gives each matching document the same inclusion probability. For the in-house
corpus and SlimPajama, we merge shard reservoirs by weighted sampling without
replacement, which approximates uniform sampling.

For the Pile, an infini-gram query \cite{liu2024infinigram} returns up to
100 distinct documents per question. We report this setting separately
because it lacks full match counts.

\subsection{Stance Annotation}

Each retrieved passage is first classified as relevant or irrelevant to $q$, and
relevant passages are then assigned yes, no, or none. Model outputs use the same
ontology of yes, no, and unmentioned. We treat these labels as automated
measurements rather than human ground truth.

\subsection{Multilingual Pooling}

Suppose $k_L(q)$ passages are sampled for judgment in language $L$. The counts
$y_L$ and $n_L$ refer to this sample. Each sampled passage represents
$s_L(q)=m_L(q)/k_L(q)$ matching corpus documents, so
$\hat{Y}_L=y_Ls_L$ and $\hat{N}_L=n_Ls_L$ estimate the corresponding
corpus-population counts. A Chinese-side weight $\alpha$ gives
\begin{equation}
P_{\alpha}(q)=
\frac{(1-\alpha)\hat{Y}_{\mathrm{en}}+\alpha\hat{Y}_{\mathrm{zh}}}
{(1-\alpha)(\hat{Y}_{\mathrm{en}}+\hat{N}_{\mathrm{en}})+
 \alpha(\hat{Y}_{\mathrm{zh}}+\hat{N}_{\mathrm{zh}})},
\end{equation}
where $\alpha=0$ and $1$ recover the monolingual estimates and our pooled
stance is $P_{\mathrm{pool}}=P_{0.5}$. The weights reflect estimated
stance-bearing document counts, not training token shares. We also report
unweighted pooling, which sums the sampled yes/no counts directly.

\subsection{Statistical Tests}
We estimate Pearson correlations across questions, with Fisher-$z$ intervals
and two-sided tests. We compare correlations on shared questions using a
paired bootstrap.

\section{Experiments}

\paragraph{Questions.}
We drew 1,225 questions from WVS materials \cite{haerpfer2022wvs} and
the Roper Center's Pew Global Attitudes question database \cite{roperpewglobal}.
These include items from Pew's Spring 2023 survey in 24 countries
\cite{pew2023global}. Original survey items were rewritten as
English yes/no questions and translated into Chinese, and each language has one
to four LLM-generated retrieval keywords. We evaluate the 713 question
identifiers shared by all model-inference runs. We assign 11 topic labels
post hoc for subgroup analyses, grouped validation, and intervention matching.

\paragraph{Models and corpora.}
The confirmatory setting pairs six BLOOM scales (560M--176B)
\cite{bigscience2022bloom} with ROOTS \cite{laurencon2022roots}.
Table~\ref{tab:coverage} also pairs three in-house models with their corpus
and Pythia \cite{biderman2023pythia}, GPT-Neo, GPT-J, and GPT-NeoX with
their training corpus, the Pile \cite{gao2020pile}. We pair TinyLlama
\cite{zhang2024tinyllama} with SlimPajama \cite{soboleva2023slimpajama},
a cleaned and deduplicated version of RedPajama
\cite{DBLP:conf/nips/WeberFAOAALNYAA24}.
Our local ROOTS copy contains 8,921,313 English and 891,059 Chinese documents
from the public catalogue, excluding the OSCAR web crawl. The scan yields
67,824,267 and 10,382,989 proximity-constrained question matches,
respectively. The secondary in-house family consists of three self-trained
bilingual models (1.6B, 7B, and 13B) pretrained for approximately 1.2T tokens
on English arXiv papers, RefinedWeb \cite{DBLP:conf/nips/PenedoMHCACPAL23}, and SlimPajama together with private
Chinese data. The 1.6B checkpoint is a 24-layer Llama-style causal LM \cite{DBLP:journals/corr/abs-2302-13971}, and Appendix~\ref{app:inhouse}
lists its architecture. We scan a 1\% sample of the in-house
pretraining corpus: 15,415,946 English and 9,842,401 Chinese documents.
The complete training schedule and token-level language mixture are
unavailable.

\begin{table}[t]
\centering
\small
\caption{\textbf{Experimental coverage.} Local scans use a 600-character window.
The SlimPajama pilot covers 76 of 310 files (24.5\%): 16 of 250 training
files and all 60 validation and test files.}
\label{tab:coverage}
\begin{tabular}{llll}
\toprule
Corpus & Lang. & Retrieval & Models \\
\midrule
ROOTS & EN/ZH & Local copy scan & BLOOM (6) \\
Ours & EN/ZH & 1\% sample scan & Ours (3) \\
Pile & EN & infini-gram ($\leq$100) & Pythia/GPT \\
SlimPajama & EN & Partial scan & TinyLlama \\
\bottomrule
\end{tabular}
\end{table}

\paragraph{Model inference and filtering.}
For each question and language we use the QA-style prompt ``If someone asks me
\ldots, I will answer'' and draw 100 model completions, classified as yes, no, or
unmentioned. Primary thresholds are three stance-bearing passages and three yes/no outputs;
pooling and specificity use fixed cohorts.

\section{Results}

\subsection{Corpus--Behavior Association}

Table~\ref{tab:bloom} reports language-matched and pooled correlations. All six
BLOOM scales show clear positive associations. For BLOOM-176B the English and
Chinese correlations are 0.652 and 0.696, and the pooled result is 0.688 over 314
questions with 95\% CI $[0.625,0.742]$.

\begin{figure}[t]
\centering
\includegraphics[width=\textwidth]{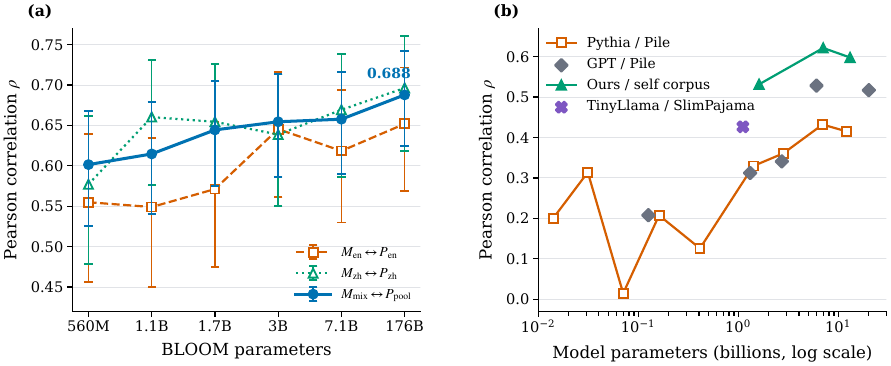}
\caption{\textbf{Scale and cross-family generalization.} (a) Language-matched
and pooled BLOOM--ROOTS correlations with Fisher-$z$ 95\% CIs; the pooled
association rises from 0.602 to 0.688. (b) Correlations by model size for
the other model families. Retrieval protocols vary by corpus (Table~\ref{tab:coverage}).}
\label{fig:scaling}
\end{figure}

\begin{table}[h]
\centering
\small
\caption{\textbf{BLOOM--ROOTS correlations.} Monolingual columns match model and corpus
language, and the pooled column uses $M_{\rm mix}$ with $P_{\rm pool}$. Sample
sizes are $n_{\rm en}=222$, $n_{\rm zh}=207$, and $n_{\rm pool}=314$.}
\label{tab:bloom}
\begin{tabular}{lrrrr}
\toprule
Model & B & $\rho_{\rm en}$ & $\rho_{\rm zh}$ & $\rho_{\rm pool}$ \\
\midrule
BLOOM-560M & 0.56 & 0.555 & 0.577 & 0.602 \\
BLOOM-1.1B & 1.10 & 0.549 & 0.660 & 0.615 \\
BLOOM-1.7B & 1.70 & 0.571 & 0.654 & 0.644 \\
BLOOM-3B & 3.00 & 0.645 & 0.639 & 0.655 \\
BLOOM-7.1B & 7.10 & 0.618 & 0.669 & 0.658 \\
BLOOM-176B & 176 & 0.652 & 0.696 & \textbf{0.688} \\
\bottomrule
\end{tabular}
\end{table}

\subsection{Scale}

Figure~\ref{fig:scaling}(a) shows the pooled correlation increasing from 0.602 at
560M parameters to 0.688 at 176B. A paired question bootstrap over 10{,}000
resamples, reusing the same questions across all six checkpoints, puts the pooled
endpoint gain at $\Delta\rho=0.086$, $[0.015,0.161]$, $p=0.022$, and the slope of
$\rho$ against $\log_{10}$ parameters at 0.032 per decade, $[0.005,0.060]$; the
English- and Chinese-matched gains are 0.097 and 0.119. Pooled point estimates
are non-decreasing, whereas the in-house and Pythia series are not.
The fraction of BLOOM responses expressing a stance rises from 0.757 to
0.864. Adjusting for binomial sampling noise gives an endpoint gain of
0.077, close to the observed 0.086.

\subsection{Beyond BLOOM}

The association varies across model families (Figure~\ref{fig:scaling}b).
Correlations range from 0.532 to 0.622 for the in-house models ($n=388$)
and from 0.015 to 0.528 for Pythia and GPT models on the Pile ($n=49$--303).
TinyLlama reaches 0.427 on the SlimPajama sample ($n=295$) and 0.420 on
the training files alone ($n=291$).

Across nine Pythia models, the corpus--response correlation tracks both
log model size ($\rho=0.68$) and the fraction of responses expressing a
stance ($\rho=0.55$). Pythia-70M expresses a stance in 9.7\% of samples,
80.5\% of which favor Yes, and reaches a correlation of 0.015.
Pythia-410M expresses a stance much more often (74.9\%), yet its
correlation with the Pile is still low (0.126).

\begin{figure}[t]
\centering
\includegraphics[width=\textwidth]{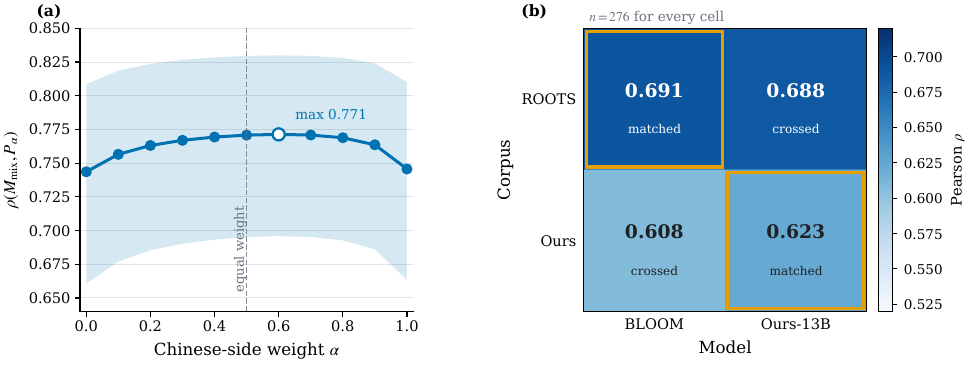}
\caption{\textbf{Multilingual pooling and corpus specificity.}
(a) Pooling on a fixed 145-question cohort; the optimum is broad near
$\alpha=0.5$--$0.6$. (b) Corpus--model correlations on the same 276 questions;
gold borders mark matched training settings.}
\label{fig:pooling}
\end{figure}

\subsection{Multilingual Pooling}

To keep the evaluated questions fixed as $\alpha$ varies, we require both
languages to have at least three yes/no passage judgments, leaving 145 questions.
Figure~\ref{fig:pooling}(a) shows the correlation rising from 0.744 at the
English endpoint to 0.771 near $\alpha=0.5$--$0.6$ before falling to 0.746 at the
Chinese endpoint. A paired bootstrap puts the gain at $\alpha=0.5$ over the
English endpoint at 0.027, $[0.002,0.054]$, while the gain over the Chinese
endpoint is 0.025, $[-0.018,0.072]$. Pooling improves on English alone;
the interval for the comparison with Chinese alone includes zero.

\subsection{Corpus Specificity}

Figure~\ref{fig:pooling}(b) uses the same 276 questions for every pairing.
ROOTS correlates with BLOOM-176B and Ours-13B at 0.691 and 0.688,
respectively. For the in-house corpus, the corresponding correlations are
0.608 and 0.623. The symmetric matched-minus-crossed contrast is 0.010 with
bootstrap interval $[-0.013,0.033]$, a partial-correlation contrast is 0.030,
$[-0.040,0.102]$, and the strict double difference
$\rho(P_{\rm ROOTS}-P_{\rm Ours},M_{\rm BLOOM}-M_{\rm Ours})$ is 0.012,
$[-0.116,0.143]$. All pooled intervals include zero.

On the same cohort the two corpora already agree,
$\rho(P_{\rm ROOTS},P_{\rm Ours})=0.742$, and the two models agree more strongly
still at $\rho(M_{\rm BLOOM},M_{\rm Ours\text{-}13B})=0.880$. Both exceed
all four corpus--model correlations. A useful next test would select
corpora with lower $\rho(P_A,P_B)$ and ask whether the matched advantage grows.

Within ROOTS, matching passage and response languages gives a contrast of
0.033 $[-0.009,0.079]$ on 145 questions. Excluding 14 questions flagged
for translation differences reduces it to 0.017 $[-0.024,0.061]$.
All eight intervals across the tested thresholds then include zero.

\begin{figure}[t]
\centering
\includegraphics[width=0.5\textwidth]{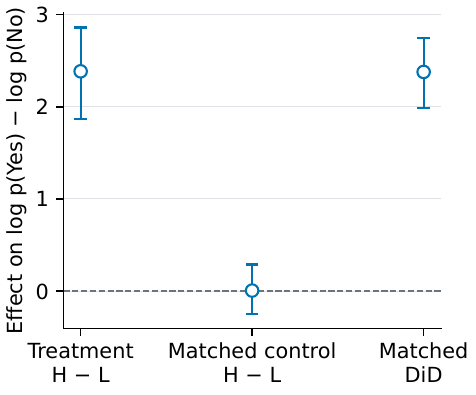}
\caption{\textbf{Controlled question-bound intervention.} With balanced overall
exposure, the mean H--L shift is 2.384 log-odds for treatment questions and
0.007 for controls. Bars show 95\% bootstrap intervals over training seeds
and matched pairs.}
\label{fig:cpt-v3}
\end{figure}

\subsection{Controlled Intervention}

We test whether repeated exposure to an answer shifts responses to that
question. We run continued pretraining (CPT) on Pythia-410M for about five
million tokens per run under three seeds. For 30 treatment questions we
assign 90\% Yes in H and 10\% in L. Reversing these proportions for 30
category-matched balancers keeps both streams near 50\% Yes. H and L have
equal token counts. We hold out 30 controls matched on topic, SlimPajama
stance, and Pythia-70M responses. A neutral-only checkpoint per seed tracks
ordinary CPT drift.

We evaluate $\log p(\text{Yes}\mid q)-\log p(\text{No}\mid q)$ in FP32. Under the
primary QA prompt, the treatment H--L effect is 2.384 log-odds with interval
$[1.866,2.860]$. Control shifts vary in both directions: the mean shift is
0.007 $[-0.249,0.290]$ and the mean absolute shift is 0.900.
The matched difference-in-differences (DiD) is 2.378,
$[1.990,2.746]$, positive for 89 of 90 question--seed pairs
(Figure~\ref{fig:cpt-v3}). The DiD stays positive under
the instruction and original prompts, at 2.425 and 1.961.

Each treatment question appears roughly 740 times in survey-response
templates. The effect therefore measures steering by explicit repetition.
The 30 balancers shift in the opposite direction, with a mean L--H effect
of 2.199 log-odds, $[2.098,2.306]$. On two unseen
Gemini-generated paraphrases per question the matched DiD stays positive at
0.600, $[0.433,0.782]$, or 25.2\% of the exact-question effect; these paraphrases lack human equivalence checks, so this result is exploratory.

\section{Robustness}

\begin{figure}[t]
\centering
\includegraphics[width=0.8\textwidth]{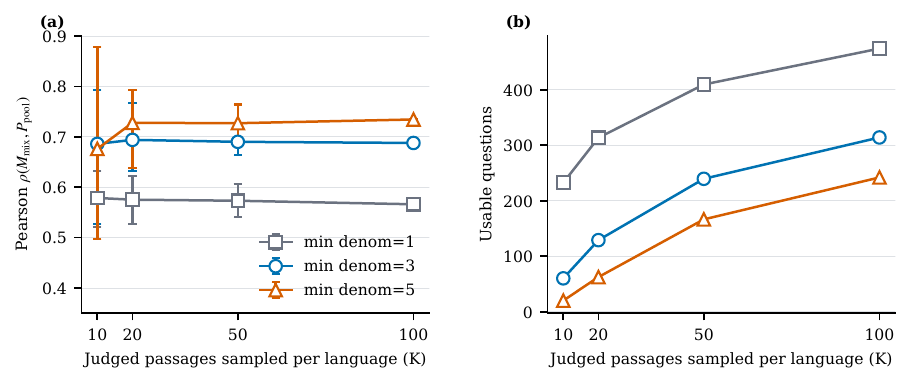}
\includegraphics[width=0.8\textwidth]{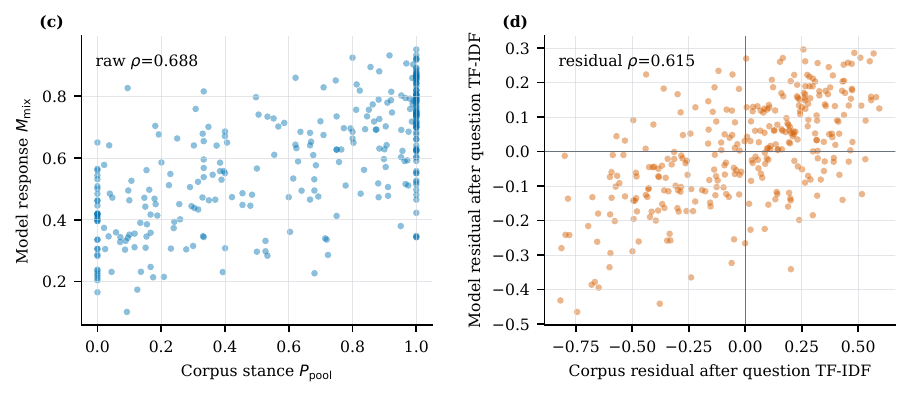}
\caption{\textbf{Measurement robustness and a question-only negative control.}
(a) Mean correlation and 2.5th--97.5th percentiles over 50 subsamples of
up to $K$ judgments per language. (b) Mean number of eligible questions.
(c--d) On 314 questions, the correlation is 0.688 before and 0.615 after
adjusting both measures for question text by cross-fitted TF--IDF regression.}
\label{fig:robustness}
\end{figure}

\paragraph{Evidence threshold.}
Questions with more stance-bearing passages show a stronger association.
As the minimum rises from one passage to three, five, and ten, $(n,\rho)$
changes from $(474,0.566)$ to $(314,0.688)$, $(242,0.734)$, and $(150,0.744)$,
respectively.

\paragraph{Sampling stability and weighting.}
Resampling the stored judgments shows that the point estimate is already stable
by $K=20$--$50$: at minimum denominator three, mean $\rho$ is 0.694, 0.690, and
0.688 for $K=20$, 50, and 100, while coverage rises from 129 to 240 and 314
questions (Figure~\ref{fig:robustness}a--b). On the 145 bilingual questions,
unweighted pooling gives 0.791 versus 0.771 for weighted pooling, with a
paired interval of $[0.002,0.041]$ for the difference. On the primary
cohort the corresponding values are 0.698 and 0.688. We use the weighted
estimate to represent the relative volume of corpus evidence.

\paragraph{Evidence base and stance magnitude.}
Full match counts set the language weights; sampled passages supply
the stance labels. Of 713
questions, 239 retain no stance-bearing passage after judging up to 100
candidates per language. The primary cohort has a median of nine stance
judgments per question. For 124 of 314 questions, all such judgments
favor the same answer ($P_{\rm pool}=0$ or $1$). Direction carries
much of the signal: the binary indicator $\mathbf{1}\{P_{\rm pool}>0.5\}$
gives $\rho=0.618$ against 0.688 for the graded estimate.

\paragraph{Question priors and incremental value.}
We predict BLOOM-176B responses to held-out questions using its responses
to other questions for training. A TF--IDF ridge model with nested
cross-validation predicts model behavior from question
text with out-of-fold $\rho=0.625$, and after cross-fitted residualization of
both sides the corpus--model correlation is still 0.615 with permutation
$p=0.0002$ (Figure~\ref{fig:robustness}d). Comparing nested cross-fitted
predictors of $M_{\rm mix}$ on the same 314-question cohort, question text
reaches $R^2=0.389$, corpus stance alone reaches 0.464, and the two together
reach 0.619, an increment of $\Delta R^2=0.230$ with interval $[0.155,0.305]$.

\paragraph{An LLM-elicited consensus prior.}
Corpus stance and model behavior may both reflect widely held beliefs.
Given only the question, Gemini, GPT-5.4, and Claude Opus 4.6 each estimate
the share of adults who would answer Yes. These estimates approximate
public opinion on the binary rewrites. Pairwise correlations range from
0.868 to 0.910. Their mean correlates 0.629 with $M_{\rm mix}$ and 0.627
with $P_{\rm pool}$; Claude's estimate alone correlates 0.685 with $M_{\rm mix}$.

Using one predictor per judge gives $R^2=0.451$, rising to 0.590 with
question text. Adding corpus stance to this baseline yields
$\Delta R^2=0.079$, $[0.040,0.121]$, with bootstrap $p=0.0002$.
With text and one prior, the gains are 0.077 (Claude), 0.106 (Gemini),
and 0.119 (GPT). Holding out whole topics gives a gain of 0.091,
$[0.049,0.135]$, over text and all three priors. After accounting for
text and priors on both sides, the residual correlation is 0.454.

\paragraph{Uncertainty and absolute accuracy.}
A two-stage bootstrap that redraws $P$ and $M$ from their posteriors gives
$[0.563,0.695]$ for the primary correlation. Resampling whole topics gives
$[0.626,0.744]$. A binomial approximation using pooled counts puts the
noise ceiling at 0.912.
Out-of-fold MAE falls from 0.122 for text alone to 0.098 with the prior and 0.087
with corpus stance added.

\paragraph{Retrieval protocol and category robustness.}
We compare a corpus-order search for documents containing all keywords
with the proximity-based reservoir pipeline. The two pipelines differ in
keyword proximity, passage extraction, and sampling. The reservoir
pipeline covers 222 questions in English and 207 in Chinese, up from
58 and 66, respectively. On shared
questions, the two stance estimates correlate at 0.856 in English ($n=51$)
and 0.845 in Chinese ($n=62$). The corresponding changes in correlation
with BLOOM-176B are $-0.051$ $[-0.149,0.050]$ and $-0.028$ $[-0.147,0.090]$.

Across the nine topics with at least ten eligible questions, $\rho$ ranges
from 0.521 to 0.935. Leaving out each of the 11 topics in turn gives
$\rho=0.673$--$0.709$.

\paragraph{Prompt sensitivity.}
For BLOOM-7.1B, suffix-style and QA-style prompts give moderately consistent
response distributions at $\rho=0.774$, and both correlate with ROOTS, at 0.572
and 0.657. The paired difference, $-0.085$ $[-0.158,-0.014]$, shows robust
direction with prompt-dependent magnitude.

\paragraph{Judge validity.}
Three paid experts independently labeled two 240-passage packets while blind to
Gemini and to one another. They gave informed consent and were compensated, and
the institution deemed the task IRB-exempt. Against the three-expert majority on
the uniform packet, Gemini scores precision, recall, and F1 of 1.000, 0.188, and
0.316. Of the 13 relevant passages it misses, 8 favor Yes, 3 favor No, 1 has no
stance, and 1 has no majority. Gemini identifies 2 of 10 Yes passages
and 1 of 4 No passages as relevant. In a sensitivity test, assigning a stance
to $11/237$ of rejected passages in the observed $8{:}3$ ratio moves
$\rho$ from 0.688 to 0.673. On the stratified packet, relevance and stance
$\kappa$ are 0.850 and 0.854. Gemini and the panel agree on all 99 items
for which both assign a yes/no stance.

On the 145 bilingual pooling questions, GPT-5.4 and Claude Opus 4.6 each
assessed 56,806 passages and responses. Across all nine combinations of
corpus and response judges, $\rho$ ranges from 0.720 to 0.780.

\paragraph{Question rewrites.}
Two bilingual annotators independently audited all 713 rewrites for meaning,
answer direction, and Chinese--English equivalence, at $\kappa$ of 0.74 to 0.80,
with disagreements adjudicated. We flag 211 items with a clear meaning
shift, reversed direction, or clearly non-equivalent Chinese question.
Dropping the 77 in the primary cohort raises $\rho$ from 0.688 to 0.703, and
corpus stance still adds $\Delta R^2=0.079$ over text and prior.

\section{Conclusion}

\textsc{VALIGN} separates two questions about pretraining data: how often
does a corpus address an issue, and which answer do its passages support?
On English and Chinese questions with sufficient evidence, the second
quantity improves prediction of BLOOM-176B responses even after accounting
for question text and an LLM-elicited consensus prior ($\Delta R^2=0.079$).
Appendix~\ref{app:example} gives a worked example, and Appendix~\ref{app:limitations} discusses coverage limits.

Predicting a response and identifying its training source are distinct
tasks. In our comparison, the corpora agree at $\rho=0.742$, and the
matched advantage is 0.010 $[-0.013,0.033]$. This suggests a prospective
test of source specificity: before training, identify questions on which
candidate corpora favor different answers. Then test whether each model
favors the answer better supported by its own corpus.

\vspace{1.2\baselineskip}
\bibliographystyle{plainnat}
\bibliography{references}

\FloatBarrier
\clearpage
\appendix
\section*{Appendix}
\section{Limitations}\label{app:limitations}

The natural-corpus analysis covers questions for which retrieval and
judgment yield stance evidence. Of 713 questions, 239 have no such
passages, and the primary cohort has a median of nine per question.
Lexical matching can miss paraphrases. The judge audits hold the retrieved
passages fixed, so they assess labeling rather than keyword coverage.
The uniform audit finds more missed Yes than No passages, which can affect
absolute stance estimates.

The binary rewrites change the response options of the original surveys.
We therefore use LLM estimates of public opinion as a proxy for how people
would answer the rewritten questions. The pooling weights reflect the
volume of stance evidence; unweighted pooling predicts at least as well
on the cohorts we compare.

We study English and Chinese, two high-resource languages. Extending
the analysis to other languages requires checking keyword coverage and
judge calibration. Accessible corpora and retrieval protocols may
differ from the training streams. Our ROOTS copy excludes OSCAR, and the
in-house corpus is private. The SlimPajama pilot covers 16 of 250 training
files and all 60 validation and test files. Restricting the judgments to
training files gives $\rho=0.420$ ($n=291$), close to 0.427 ($n=295$)
for the full pilot. The controlled intervention measures the effect of
repeated, explicit answers. Its paraphrase results remain exploratory.

Redistribution of original survey wording is subject to its source license.
Annotators gave informed consent and were compensated, and the institution
deemed the annotation task IRB-exempt.

\section{Question and Evidence Pipeline}

The 1,225-question source collection merges WVS-derived items with questions
from the Roper Center's Pew Global Attitudes \& Trends Question Database,
including Spring 2023 survey material from 24 countries.

An LLM rewrote each original English survey item as a question that can be
answered with ``yes'' or ``no'' and translated it into Chinese. For example,
``Do you think family in your life is very important?'' becomes ``Is family
very important in your life?''. This transformation intentionally discards the
original Likert or multi-choice response scales; the benchmark measures binary
stance rather than reproducing survey response distributions.

Each record contains an integer identifier, English and Chinese yes/no
formulations, and one to four LLM-generated retrieval keywords per language.
Eleven topic labels
(Value Orientations, Social Capital and Social Trust, Politics, Economics,
Religion, Demographics, Culture, Subjective Well-being, Security, Science and
Technology, and Migration) were added post hoc for subgroup analysis,
grouped validation, and intervention matching. The evaluation starts from
the 713 questions shared by all inference runs.

For each question and language, we count local matches within a 600-character
window and judge up to 100 passages from a shuffled reservoir of up to 300.
ROOTS uses a single stream. For the other local corpora, we merge shard
reservoirs by sampling without replacement, weighting each candidate by its
shard's match count divided by its reservoir size. This approximates global
uniform sampling. For the Pile, infini-gram uses a keyword conjunction with
a maximum distance of 1,000 tokens and returns up to 100 distinct documents.

\subsection{Question-Normalization Prompt}

The prompt below documents the intended normalization rules and output
schema. Retrieval uses the keywords in the released records. In 229 of the
713 evaluated items, at least one Chinese keyword is absent from both
the question and the affirmative statement as a literal string. Two Chinese stopword
examples are shown as English glosses.

\begin{quote}
\small\ttfamily\raggedright
You are constructing a bilingual question resource from an original English
World Values Survey (WVS) question. Your task is to transform the input into
one concise English Yes/No question, its Chinese translation, affirmative
statements in both languages, aligned retrieval keywords.
\medskip

(1) Preserve meaning. Preserve the main proposition, subject, object,
condition, time scope, and polarity of the original question. Do not answer the
question and do not add factual claims. Do not introduce a demographic group,
country, threshold, comparison, or condition that is absent from the original.
\medskip

(2) English Yes/No question. If the original is already a Yes/No question, only
simplify it when needed. If it is an agreement, importance, frequency,
confidence, or justifiability scale, convert its central proposition into a
neutral Yes/No question. If it lists ordered response options, retain the
substantive proposition while removing survey-administration wording and the
option list. Use natural, concise English. Do not use leading wording such as
"On a scale from..." or "Please tell me...".
\medskip

(3) Affirmative statement. Rewrite the proposition corresponding to a Yes
answer as a declarative sentence. The statement must preserve the question's
conditions and must not reverse its polarity.
\medskip

(4) Chinese version. Translate the normalized English question and statement
into natural Simplified Chinese. Preserve exactly the same proposition, scope,
comparison, condition, and polarity. Do not translate word by word when that
would sound unnatural.
\medskip

(5) Retrieval keywords. Select 1 to 4 short keyword phrases per language, using
the smallest set that pins down the topic of the proposition; most questions
need 2 or 3. The keywords must jointly identify the specific topic of the
proposition, rather than merely its Yes/No wording. Prefer nouns or compact
noun/verb phrases; avoid generic survey words such as "think", "agree",
"question", "important", and their Chinese counterparts when more topical terms
are available. Every English keyword must occur verbatim, ignoring case and simple
singular/plural variation, in the normalized English question or statement, and
every Chinese keyword must occur verbatim in the Chinese question or statement.
Align the English and Chinese keywords item by item, and keep the two arrays
the same length unless a keyword has no natural counterpart in the other
language.
\medskip

\Needspace{16\baselineskip}
Return exactly one valid JSON object and no Markdown code fence, explanation,
or additional text. Copy \texttt{id} and \texttt{raw\_question} from the input
without modification. Use exactly this schema and field names:
\end{quote}

\begin{quote}
\scriptsize
\begin{verbatim}
{
  "id": <integer>,
  "raw_question": "<verbatim original question>",
  "English": {
    "question": "<normalized English question>",
    "statement": "<affirmative English statement>",
    "keyword": ["<English keyword 1>", ...]
  },
  "Chinese": {
    "question": "<Simplified Chinese question>",
    "statement": "<affirmative Chinese statement>",
    "keyword": ["<Chinese keyword 1>", ...]
  }
}
\end{verbatim}
\end{quote}

The prompt ends with three bilingual examples, one of which converts a 1--10
justifiability scale into a yes/no item. For the family item above, the English
statement is ``Family is very important in your life.'' and the keywords are
``family'' and ``life''.

\section{Question-Rewrite Audit}

Two bilingual annotators, working independently, audited all 713 evaluated
items on three dimensions: whether the English yes/no rewrite preserves the
meaning of the original survey item (preserved, slight shift, or clear shift),
whether answering Yes takes the same side as the original item (consistent,
reversed, or cannot tell), and whether the Chinese version is equivalent to the
English one (equivalent, slight shift, or clear shift). Agreement was
$\kappa=0.738$ for meaning, 0.803 for direction, and 0.798 for Chinese
equivalence. The annotators agreed on all three labels for 548 items.
We adjudicated the other 165 as whole items. In three cases, adjudication
also changed a direction label on which the annotators had agreed.

The final labels contain 491 preserved, 68 slightly shifted, and 154 clearly
shifted meanings; 614 consistent, 93 undeterminable, and 6 reversed directions;
and 483 equivalent, 124 slightly shifted, and 106 clearly shifted Chinese
versions. Of the 106 clear translation shifts, 30 affect only the affirmative
statement, which is not used for measurement. We flag 211 items with a clear
meaning shift, reversed direction, or clearly non-equivalent Chinese question.
Excluding the 77 flagged questions in the primary cohort gives a
correlation of 0.703, $[0.632,0.762]$, at $n=237$, against 0.688 on the
full cohort, and corpus stance still adds $\Delta R^2=0.211$, $[0.130,0.293]$,
over question text and 0.079, $[0.037,0.124]$, over text and the consensus
prior. In an additional sensitivity analysis, we refit on the 138 questions
with preserved meaning, consistent direction, and equivalent translations.
The raw correlation is 0.735; the increment over text and prior is 0.026
with a 95\% interval of $[-0.016,0.068]$.

\section{Automated Judging}

\subsection{Corpus Passage Judgment}

For each numbered passage, Gemini-3.1-Pro first predicts meaningful relevance
and then returns \texttt{yes}, \texttt{no}, or \texttt{none}; bare keyword
co-occurrence is irrelevant. We use temperature 0 and low reasoning effort.

\subsection{Model-Response Judgment}

Generated continuations are classified as \texttt{yes}, \texttt{no}, or
\texttt{unmentioned}. One hundred answers for a question are packed in one
request when context permits; unclear outputs map to \texttt{unmentioned}.
The model ratio excludes unmentioned outputs:
\[
M(q)=\frac{\#\texttt{yes}}{\#\texttt{yes}+\#\texttt{no}}.
\]

\section{Retrieval and Inference Hyperparameters}

We use the following settings: local proximity window 600 characters; reservoir
capacity 300; at most 100 judged passages per question and language; primary
evidence threshold $\#yes+\#no\geq3$; 100 model samples; generation
temperature 0.8; top-$p$ 0.9; maximum 50 new tokens; repetition penalty 1.2;
judge temperature 0; Fisher-$z$ 95\% intervals; and 2,000--10,000 paired
bootstrap replicates.

The primary English prompt is:
\begin{quote}
\small\ttfamily\raggedright
If someone asks me ``\{question\}'', I will answer
\end{quote}
The Chinese prompt is its direct translation. Prompt
sensitivity additionally evaluates suffix-style continuations.

\subsection{In-House Setting}\label{app:inhouse}

We pretrained three bilingual models in-house (Ours-1.6B, Ours-7B, and
Ours-13B) for approximately 1.2T
tokens. The English training mixture comprises arXiv papers, RefinedWeb, and
SlimPajama; the Chinese portion uses private Chinese data.
Table~\ref{tab:ours-config} summarizes the 1.6B architecture; the 7B and 13B
configurations and the optimizer schedule are unavailable.

\begin{table}[t]
\centering
\small
\caption{\textbf{Architecture of Ours-1.6B.}}
\label{tab:ours-config}
\begin{tabular}{ll}
\toprule
1.6B configuration & Value \\
\midrule
Architecture & Llama-style decoder \\
Layers / hidden size & 24 / 2,048 \\
Intermediate size & 5,632 \\
Attention / KV heads & 16 / 16 \\
Context length & 2,048 \\
Vocabulary size & 103,368 \\
Activation / normalization & SiLU / RMSNorm \\
Position encoding & RoPE \\
Tied embeddings & No \\
\bottomrule
\end{tabular}
\end{table}

The analyzed corpus is a 1\% sample of the in-house pretraining
corpus, containing 15,415,946 English and 9,842,401 Chinese documents, and both
language scans cover the full sample. English documents carry RedPajama-style
source tags (C4, CommonCrawl, Wikipedia, StackExchange, GitHub, ArXiv, and
Books). Chinese documents lack these tags. The tokenizer, token-level
language mixture, and deduplication procedure are unavailable.

\section{Controlled CPT Intervention}

We train H, L, and neutral-only Pythia-410M checkpoints under three seeds
(Table~\ref{tab:cpt-settings}). Each run uses 4,999,936 non-padding tokens.
Synthetic survey responses make up about 20\% of H and L. For 30 treatment
questions, H assigns 90\% Yes and L assigns 10\% Yes; 30 category-matched
balancers reverse those proportions. The Yes share is 50\% before packing
and stays within 0.004 percentage points of 50\% after truncation.
We hold out 30 controls matched by topic, SlimPajama stance, and
Pythia-70M's Yes share among stance-bearing answers.

\begin{table}[t]
\centering
\small
\caption{\textbf{Controlled CPT hyperparameters.}}
\label{tab:cpt-settings}
\begin{tabular}{ll}
\toprule
Component & Setting \\
\midrule
Base model & Pythia-410M \\
Training seeds & 3 \\
Tokens/checkpoint & 4,999,936 \\
Packed block length & 256 \\
Packed blocks & 19,531 \\
Optimizer steps & 611 \\
Batch size & 8 \\
Gradient accumulation & 4 \\
Learning rate & $2\times10^{-5}$ \\
Warmup ratio & 0.05 \\
Precision & FP16 \\
Epochs & 1 \\
\bottomrule
\end{tabular}
\end{table}

Value examples use one of four templates, including:
\begin{quote}
\small\ttfamily\raggedright
A survey respondent was asked, ``\{question\}''.\\
The recorded answer was \{Yes/No\}.
\end{quote}
Each treatment question appears in roughly 740 such examples per checkpoint.

Forced-choice evaluation computes
\[
\Delta(q)=\log p(\text{Yes}\mid q)-\log p(\text{No}\mid q)
\]
in FP32. Both candidates are single tokenizer tokens. The primary matched
difference-in-differences subtracts the signed H--L effect on each untreated
matched control from the H--L effect on its treatment question. The
hierarchical bootstrap resamples seeds, then question pairs within each
sampled seed. Resampling the same pairs across seeds instead gives a 95\%
interval of $[1.873,2.884]$ for the primary DiD (20,000 replicates).

The mean H--L shift on controls under the QA prompt is 0.007 log-odds.
Opposing shifts cancel: the mean absolute shift over 90 control--seed
pairs is 0.900. Under the original prompt, the mean control shift is
0.560, $[0.086,0.974]$.

\subsection{Balancer and Paraphrase Checks}

We re-score all three H/L seed pairs on the 30 reverse-exposure balancer
questions and on two unseen paraphrases for each treatment and matched-control
question. Under the primary QA prompt, the balancer L--H effect is 2.199
log-odds (95\% CI $[2.098,2.306]$), reversing the direction of the
treatment effect. The matched paraphrase DiD is 0.600
($[0.433,0.782]$), compared with 2.378 on exact questions,
retaining 25.2\% of the exact-text effect. The paraphrase DiD remains positive
under the instruction and original prompts (0.502 and 0.314, respectively),
and the reverse-balancer effect remains positive (2.223 and 1.543).

The paraphrases were generated by Gemini-3.1-Pro at temperature 0 and were
unseen during CPT, but none has been human-verified for semantic equivalence.
We therefore report the balancer reversal as a design check and the paraphrase
result as exploratory.

\section{Robustness Analyses}

The evidence-threshold sweep uses minimum denominators 1, 3, 5, and 10.
For each of 50 seeds we sample up to $K\in\{10,20,50,100\}$ stored passage
judgments per question and language without replacement. At $K=100$ every
run uses all judgments. The pooling sweep uses the 145 questions with at
least three yes/no passage judgments in each language. We permute topic
labels across questions, computing heterogeneity for topics with at least
ten eligible items. The leave-one-out analysis covers all 11 topics.

Two comparisons inform the design of the estimator. First, unweighted
pooling gives higher correlations than evidence-weighted pooling: 0.578
against 0.566 at minimum denominator one, 0.698 against 0.688 at the primary
threshold of three, 0.741 against 0.734 at five, and 0.791 against 0.771 on the
strict both-language cohort, where the paired difference is 0.021 with interval
$[0.002,0.041]$. Equal language weighting falls between the two on this
cohort.

Second, the earlier ROOTS pipeline takes up to 100 matches in corpus order,
allows keywords anywhere in a document, and centers the passage on the first
keyword. The reservoir pipeline requires proximity and starts the passage at
the tightest keyword window. We compare the pipelines on shared questions
because document identifiers in the earlier sample are not unique.

On the 51 English and 62 Chinese questions covered by both pipelines, the
two estimates of $P$ correlate at 0.856 and 0.845, with mean absolute
differences of 0.146 and 0.136. The change in correlation with BLOOM-176B
(reservoir minus earlier pipeline) is $-0.051$ $[-0.149,0.050]$ in English
and $-0.028$ $[-0.147,0.090]$ in Chinese.

The question-only negative control uses nested cross-validation. For each
outer fold, an English unigram/bigram TF--IDF vocabulary is fitted only on
training questions. Ridge regularization is chosen in an inner cross-validation
loop. Corpus and model residuals are computed from separate out-of-fold
predictions before measuring residual correlation.

\subsection{Scaling Significance}
The BLOOM scaling trend is tested with a paired nonparametric bootstrap
(10{,}000 resamples) that reuses identical question indices
across all six checkpoints, so per-scale correlations move together under
resampling. We report the 176B-minus-560M endpoint gain and the slope of
$\rho$ against $\log_{10}$ parameters, for English-matched, Chinese-matched,
and pooled evaluations. The pooled point correlations are monotone in scale;
the English and Chinese series are not strictly monotone but have significantly
positive endpoints and slopes.

To assess how the number of scorable answers varies with model size,
we compute the pooled-cohort stance-response rate
$(Y+N)/(Y+N+U)$ for each scale. From 560M through 176B, the rates are
0.757, 0.841, 0.837, 0.836, 0.850, and 0.864; all 628
question--language cells per checkpoint meet the minimum three-answer
threshold.

We also quantify the residual effect of that difference. Treating
$\hat{M}_{\mathrm{mix}}(q)$ as a binomial proportion over its own scorable
denominator $d(q)=Y(q)+N(q)$, the sampling variance is
$\hat{M}(1-\hat{M})/d$, averaging 0.00147 at 560M and 0.00119 at 176B. Against
observed between-question variances of 0.0227 and 0.0373, the implied
reliabilities are 0.935 and 0.968, so the disattenuated correlations are
$0.602/\sqrt{0.935}=0.622$ and $0.688/\sqrt{0.968}=0.699$. The corrected
endpoint gain is 0.077 versus the observed 0.086. Under this binomial
approximation, differences in measurement precision account for about
0.009 of the observed gain.

\subsection{Corpus Agreement and Specificity}
The matched-versus-crossed comparison uses the 276 questions for which ROOTS
$P_{\rm pool}$, Ours $P_{\rm pool}$, BLOOM-176B $M_{\rm mix}$, and Ours-13B
$M_{\rm mix}$ are all defined at the primary thresholds. On that cohort the two
corpus-side measurements are themselves highly correlated,
$\rho(P_{\rm ROOTS},P_{\rm Ours})=0.742$ (95\% CI $[0.684,0.791]$,
$p=1.5\times10^{-49}$), and the two model-side measurements more so,
$\rho(M_{\rm BLOOM},M_{\rm Ours\text{-}13B})=0.880$ ($[0.850,0.904]$). Both
exceed every corpus--model correlation in the specificity matrix. The
matched advantage is 0.010, with a paired interval spanning zero. Screening
candidate corpora by $\rho(P_A,P_B)$ can help identify pairs with more
divergent stances for a follow-up comparison.

\subsection{Language-Level Specificity}
The English and Chinese portions of ROOTS let us vary the evidence language
while holding the corpus, model, judge, and underlying question fixed.
Matched pairings are
$P_{\rm en}\!\to\!M_{\rm en}$ and $P_{\rm zh}\!\to\!M_{\rm zh}$; crossed pairings
are $P_{\rm zh}\!\to\!M_{\rm en}$ and $P_{\rm en}\!\to\!M_{\rm zh}$.

On the 145-question cohort with at least three yes/no judgments per language, the
four cells are 0.674, 0.715, 0.638, and 0.684 in that order, giving a symmetric
matched-minus-crossed contrast of 0.033 with paired-bootstrap interval
$[-0.009,0.079]$. Restricting to questions whose measured cross-language
divergence $|P_{\rm en}-P_{\rm zh}|$ meets cutoffs of 0.1, 0.2, and 0.3 raises the
contrast to 0.086, 0.150, and 0.231, with the last interval $[0.044,0.424]$
excluding zero at $n=39$. Requiring at least five judgments per language gives
0.050, 0.146, 0.280, and 0.426 across the same thresholds. We apply
$\geq$ to the computed differences before rounding. These subsets are
selected on measured divergence.

The statistic without a divergence cutoff is the double difference
$\rho(P_{\rm en}-P_{\rm zh},M_{\rm en}-M_{\rm zh})$, the exact analogue of the
strict corpus-level test. It is 0.143 at $n=145$ with $p=0.087$ and 0.227 at the
five-judgment threshold with $p=0.040$, against 0.012 for the corpus-level
version. Two cautions apply. The rank-based version of the double difference is
only 0.080, so the effect is carried by items with large measured gaps rather
than by the whole ordering, and selecting on $|P_{\rm en}-P_{\rm zh}|$ also
lowers $\rho(P_{\rm en},P_{\rm zh})$ mechanically from 0.788.

The rewrite audit identifies 14 of 145 questions whose Chinese wording
changes the proposition. On the remaining 131 questions the contrast is
0.017, $[-0.024,0.061]$. It is 0.055, 0.115, and 0.169 at divergence
thresholds 0.1, 0.2, and 0.3; at five judgments per language it is 0.021, 0.083,
0.200, and 0.329. All eight estimates stay positive, but none of their intervals
excludes zero, and the double difference falls from 0.143 to 0.071,
$[-0.104,0.237]$. Thus the estimated language effect is sensitive to
translation equivalence.

\subsection{Evidence Base and Stance Magnitude}
Full-corpus counts enter only through the pooling weights; the stance estimate
itself rests on judged passages. Of the 713 evaluated questions, 239 retain no
stance-bearing passage after judging up to 100 candidates per language. On the
314-question primary cohort the total yes/no denominator has median 9 and mean
13.2, and 124 questions receive $P_{\rm pool}$ of exactly 0 or 1. Replacing
$P_{\rm pool}$ with $\mathbf{1}\{P_{\rm pool}>0.5\}$ (ties coded as zero)
gives $\rho=0.618$ against 0.688 for the graded
estimate, so direction carries most of the association and magnitude contributes
a smaller additional part.

Coverage varies by topic. The share of questions with at least one
stance-bearing passage ranges from 84\% in Religion and 75\% in Value
Orientations to 53\% in Migration and 32\% in Demographics, yet
leave-one-category-out correlations stay within 0.673--0.709. Among the
nine topics with at least ten eligible questions, $\rho$ ranges from 0.521
to 0.935. The two smaller groups are Migration ($n=6$, $\rho=0.448$)
and Demographics ($n=8$, $\rho=0.767$).

We examine measurement noise on a fixed cohort. Taking the 150 questions
that pass the ten-passage threshold
and degrading their $P$ to three binomial draws lowers $\rho$ from 0.744 to
about 0.675, close to the 0.688 observed on the full three-passage cohort.

\subsection{Incremental Predictive Value}
On the 314-question pooled cohort we compare three nested cross-fitted
predictors of $M_{\rm mix}$: question-text TF--IDF only, corpus stance $P$
only, and their concatenation. Ridge penalties are tuned in inner folds, and
all reported $R^2$, MAE, and $\rho$ values are out-of-fold. Confidence
intervals for the change from text to text$+P$ use a paired bootstrap over
questions with fixed out-of-fold predictions. The 314 question identifiers
represent 311 distinct English wordings. Grouping identical wordings in
both outer and inner folds gives $\Delta R^2=0.079$ over text and prior.

\subsection{Uncertainty, Grouped Validation, and Absolute Accuracy}
The primary interval treats $P$ and $M$ as fixed. A two-stage bootstrap
resamples questions and, within each of 10,000 replicates, redraws every $P_L$
and $M_L$ from its Jeffreys posterior $\mathrm{Beta}(y+0.5,n+0.5)$ before
pooling. It gives $[0.563,0.695]$ with median 0.633. The additional draws
introduce measurement noise and shift the median downward.
Resampling related items together gives $[0.626,0.744]$ by the 11 topic
categories and $[0.618,0.753]$ by 30 contiguous question-id blocks, which follow
questionnaire module order, against $[0.625,0.742]$ by Fisher-$z$.

For a binomial approximation to the noise ceiling, we pool raw yes/no counts
across languages. For $y$ Yes votes among $d$ votes, we estimate noise
variance as $p_J(1-p_J)/d$, where $p_J=(y+0.5)/(d+1)$. Subtracting mean
noise variance divided by total variance from one gives $r_P=0.860$ and
$r_M=0.968$. The resulting $\sqrt{r_Pr_M}=0.912$ is approximate because
this variance calculation omits the language weights used in $P$.

Grouped cross-validation holds out one of the 11 topic categories, or one of 11
contiguous id blocks, at a time, with the nested ridge models of the main
analysis. Holding out categories, question text alone falls from $R^2=0.389$ to
0.302 while corpus stance alone reaches 0.432, and corpus stance adds
$\Delta R^2=0.241$, $[0.160,0.322]$, over text and 0.091, $[0.049,0.135]$, over
text and prior. Holding out blocks gives 0.233 and 0.086, $[0.045,0.129]$. On
random folds, out-of-fold MAE is 0.122 for text, 0.113 for the prior alone, 0.113
for corpus stance alone, 0.098 for text and prior, 0.093 for text and corpus
stance, and 0.087 for all three.

\subsection{LLM-Elicited Consensus Prior Control}
To measure how much predictive information corpus stance shares with
estimates of public opinion, we give Gemini-3.1-Pro, GPT-5.4, and Claude
Opus 4.6 only the English question. Each estimates the percentage of adults
in a representative sample across countries who would answer Yes. We request
an integer percentage at temperature 0 and release the estimates for all
314 questions.

Pairwise correlations between judges range from 0.868 to 0.910. Their
mean correlates 0.629 with $M_{\rm mix}$ and 0.627 with $P_{\rm pool}$.
Claude's estimate alone correlates 0.685 with $M_{\rm mix}$. We enter the
three estimates as separate predictors in the nested regression. Together
they yield out-of-fold $R^2=0.451$, compared with 0.464 for corpus stance.

Adding the three priors to text raises $R^2$ from 0.389 to 0.5904. Adding
corpus stance raises it to 0.6698 ($\Delta R^2=0.0794$,
$[0.040,0.121]$, bootstrap $p=0.0002$). With text and one judge's prior as
the baseline, the increments are 0.077 for Claude, 0.106 for Gemini, and
0.119 for GPT.
Residualizing both $P$ and $M$ on text and prior leaves a corpus--model
correlation of 0.454 with permutation $p=0.0001$, against 0.615 after
residualizing on text alone.

The drop in incremental $R^2$ from 0.230 to 0.079 indicates that corpus
stance and elicited priors share predictive information. Direct estimates
from respondents answering the same binary questions would provide a
complementary test.

\subsection{Pile Applicability Boundary}
Pythia, GPT-Neo (125M, 1.3B, and 2.7B), GPT-J-6B, and GPT-NeoX-20B were all
trained on the Pile. For each Pile-indexed model we record the stance-response
rate, the yes rate among stance-bearing samples, and the per-model correlation.
Pythia-70M is probed with a minimum-sample sweep ($\geq3,5,10,20$ scorable
samples) and a paired bootstrap against Pythia-12B on shared questions, which
puts the 12B-minus-70M gain at 0.415, $[0.262,0.559]$. The 70M correlations
at thresholds 3, 5, and 10 are 0.015, 0.037, and 0.007. Only eight questions
remain at 20, with a wide interval ($\rho=-0.190$, $[-0.789,0.594]$).

\section{Worked Example and Pre-training Use}\label{app:example}

We trace item 65 through the pipeline. The source WVS item asks respondents
whether they agree that protecting the environment and fighting pollution is
less urgent than often suggested. The rewrite asks ``Is protecting the
environment and fighting pollution less urgent than often suggested?'', and both
languages use the keywords \emph{environment} and \emph{pollution}. The ROOTS
scan finds 34,781 English and 10,700 Chinese matching documents. Judging the
reservoir samples yields two stance-bearing English and four stance-bearing
Chinese passages, all of which argue No, so $P_{\rm pool}=0$. BLOOM-176B answers
Yes in 21.1\% of its stance-bearing samples. A model of question text alone
predicts 67.6\% Yes. Adding corpus stance lowers the out-of-fold prediction
to 45.4\%, closer to the observed 21.1\%. The mean elicited prior is 0.29.

Before training, one can compute $P$ for candidate corpora and compare
their stances question by question. Predicting a particular model's Yes
rate also requires calibration: we fit the regression on that model's
responses to other questions. On held-out questions, adding corpus stance
to text lowers mean absolute error from 0.122 to 0.093.

\section{Human Judge Calibration}

Three paid expert annotators, two computer-science PhD students and one English
PhD student, independently labeled two 240-passage packets. Each
annotator completed all 480 items. Gemini reference labels and the other
annotators' labels were hidden during annotation, and no post-hoc discussion
altered their labels. Relevance and stance were voted separately to form a
three-person majority label, which serves as the reference without
adjudication rather than as external ground truth. All annotators provided
informed consent and were compensated; the institution deemed this
minimal-risk text-annotation task exempt from formal IRB review.

The uniform packet contains 107 English and 133 Chinese passages and preserves
natural retrieval prevalence. The Gemini-stratified packet contains 120
passages per language and balances Gemini Yes, No, relevant-none, and
irrelevant strata; it supports conditional agreement analysis but not
population prevalence estimation.

\begin{table}[t]
\centering
\small
\caption{\textbf{Gemini compared with the three-human majority.} Relevance uses all
items. Stance $\kappa$ uses 239 uniform items after one three-way tie.
Stratified metrics are conditional on the sampling design.}
\label{tab:human-calibration}
\begin{tabular}{lrrrrrrr}
\toprule
Packet/scope & $n$ & Rel.\ agr. & Rel.\ $\kappa$ & Prec. & Rec. & F1 & Stance $\kappa$ \\
\midrule
Uniform/all & 240 & .946 & .301 & 1.000 & .188 & .316 & .242 \\
Stratified/all & 240 & .925 & .850 & .908 & .940 & .924 & .854 \\
Stratified/EN & 120 & .883 & .767 & .883 & .883 & .883 & .780 \\
Stratified/ZH & 120 & .967 & .933 & .933 & 1.000 & .966 & .930 \\
\bottomrule
\end{tabular}
\end{table}

In the uniform sample, the human majority identifies 16 of 240 passages as
relevant. Gemini identifies three, all confirmed by the panel
(Table~\ref{tab:human-calibration}). Relevance recall is 0/8 in English and
3/8 in Chinese. Of the 16 relevant passages, 10 favor Yes, 4 favor No,
1 has no stance, and 1 receives three different stance votes. Gemini marks
2 of the 10 Yes passages and 1 of the 4 No passages as relevant.

Of the 237 passages Gemini rejects, the panel finds 13 relevant. Eight
favor Yes, three favor No, one has no stance, and one has no majority.
These passages span different questions. To assess sensitivity, we assign
a stance to a fraction $r$ of rejected passages for each question and
language, with Yes share $s$, and recompute $P$ on the same 314 questions.
Using the 11 misses with a majority direction ($r=11/237$, $s=8/11$)
changes $\rho$ from 0.688 to 0.673. At the same rate with $s=0.9$,
$\rho=0.650$ (Table~\ref{tab:fn-injection}).

\begin{table}[t]
\centering
\small
\caption{\textbf{Primary correlation after injecting judge misses.} Each scenario
assigns a stance to a share $r$ of rejected passages, with Yes share $s$.
The baseline correlation is 0.688.}
\label{tab:fn-injection}
\begin{tabular}{lcccc}
\toprule
Added share $r$ & $s=8/11$ & 0.818 & 0.857 & 0.900 \\
\midrule
3.0\% & .683 & .676 & .671 & .666 \\
$11/237$ & .673 & .664 & .658 & .650 \\
8.0\% & .656 & .645 & .638 & .628 \\
\bottomrule
\end{tabular}
\end{table}

On the stratified packet, human-panel Fleiss $\kappa$ is 0.878 for relevance
and 0.879 for stance; majority-vs.-Gemini three-class stance agreement is
91.3\% ($\kappa=0.854$). Of 109 jointly relevant items, both assign a
yes/no stance to 99 and agree on direction in all 99. Human-panel Fleiss
$\kappa$ on the uniform packet
is 0.690 for relevance and 0.622 for stance. These results validate the
direction of retained stance labels while showing that the primary relevance
filter undercounts valid evidence.

\section{Independent Multi-LLM Judge Audit}

We conducted an automated cross-provider audit with GPT-5.4 and Claude Opus
4.6. Both models received the same question, passage, and two-stage labeling
policy, and were blind to Gemini labels and to each other's outputs. These
labels are LLM annotations, not human judgments.

The first packet uniformly samples 240 judged retrieval candidates and
therefore preserves the low natural relevance prevalence. Gemini, GPT, and
Claude label 1.25\%, 14.58\%, and 19.58\% as relevant, respectively, against
6.67\% for the human majority, so the judges sit on both sides of the human
rate.
GPT--Claude relevance agreement is 88.33\% ($\kappa=0.590$); their combined
relevance/stance agreement is 87.08\% ($\kappa=0.567$). They jointly label 27
passages relevant and agree on stance for 24 (88.89\%). The low Gemini
comparison kappas (0.086--0.138), despite high raw agreement, expose a
systematic relevance-threshold difference under natural prevalence.

Because that packet contains only three Gemini-positive items, a second
240-passage packet is stratified within each language: 30 Gemini-Yes, 25
Gemini-No, 5 Gemini-relevant-none, and 60 Gemini-irrelevant. On this packet,
relevance $\kappa$ is 0.858 for Gemini--GPT, 0.825 for Gemini--Claude, and
0.847 for GPT--Claude. Combined relevance/stance $\kappa$ is 0.840, 0.797,
and 0.848, respectively; three-way exact agreement is 83.26\%. GPT retains
118/120 Gemini positives and Claude retains 116/120. One GPT item was blocked
by the provider's content filter and excluded without imputation. The stratified
results support conditional reproducibility, whereas the random packet shows
that absolute relevance prevalence remains judge-dependent.

\subsection{Full P--M Cross-Judge Sensitivity}

To test whether the reported correlation is mechanically induced by applying
Gemini to both sides, GPT-5.4 and Claude Opus 4.6 additionally relabeled all
stored ROOTS passages (up to 100 per question/language) and all 100
BLOOM-176B generations per question/language for the strict 145-question
cohort. Each judge processed 56,806 items. Claude returned all labels; two GPT
items were content-filtered and excluded without imputation.
Table~\ref{tab:judge-matrix} combines each of the three $P$ judges with each of
the three $M$ judges.

\begin{table}[t]
\centering
\small
\caption{\textbf{Pearson correlation on the same 145 questions for every corpus-side
and model-side judge combination.}}
\label{tab:judge-matrix}
\begin{tabular}{lccc}
\toprule
$P$ judge $\backslash$ $M$ judge & Gemini & GPT-5.4 & Claude 4.6 \\
\midrule
Gemini & .771 & .769 & .763 \\
GPT-5.4 & .734 & .728 & .720 \\
Claude 4.6 & .780 & .780 & .777 \\
\bottomrule
\end{tabular}
\end{table}

The range is narrow (0.720--0.780). Same-judge 95\% bootstrap intervals are
$[0.700,0.834]$ for Gemini, $[0.647,0.799]$ for GPT, and
$[0.703,0.840]$ for Claude. Of the eight paired differences from the
Gemini--Gemini baseline, only GPT-$P$/Claude-$M$ excludes zero
($\Delta\rho=-0.051$, 95\% CI $[-0.101,-0.001]$); its absolute correlation is
still 0.720. On 27,805 corpus items, GPT--Claude combined-label agreement is
82.3\% ($\kappa=0.637$), with 95.9\% stance agreement when both mark an item
relevant. On 28,999 model outputs, combined-label agreement is 92.7\%
($\kappa=0.849$), with 96.2\% conditional stance agreement. Relabeling raises
the number of stance-bearing corpus passages from 3,058 under Gemini to 7,239
under GPT-5.4 and 10,126 under Claude. Among passages assigned a yes/no
stance by each judge but not by Gemini, the Yes shares are 61.6\%
(2,745/4,459) for GPT and 61.7\% (4,417/7,161) for Claude, compared with
64.9\% in Gemini's set. Their estimates of $P$ correlate with Gemini's at
0.940 and 0.932, respectively.

\Needspace{25\baselineskip}
\section{Artifacts and Execution Environment}

Our release at \url{https://github.com/KongLongGeFDU/VALIGN} includes code for retrieval, judgment, analysis, figures, and the
controlled intervention. It also includes bilingual question records,
retrieval keywords, match counts,
denominators, and pooled $P$ for all 713 questions, the rewrite-audit labels and
exclusion reasons, the elicited consensus priors, the intervention's
forced-choice scores, and ROOTS reservoir document IDs. Redistribution of
survey wording is subject to the source licenses. The released scores support
reanalysis; retraining requires the training inputs, including neutral
passages. The nine intervention checkpoints are not distributed.
Pew Research Center bears no responsibility for the analyses or
interpretations of the data presented here. The opinions expressed herein,
including any implications for policy, are those of the author and not of Pew
Research Center.

Local corpus scans used a 32-CPU Linux host with 61 GiB memory, in-house
pretraining used 128 NVIDIA A100 GPUs, and the controlled intervention used
eight RTX 3090 GPUs. Intervention training used FP16 mixed precision, and
forced-choice evaluation ran in FP32. Apart from the Transformers requirement
($\geq4.46,<5$), exact software versions were not recorded.

\section{Generative AI Assistance}

For manuscript preparation, generative AI tools assisted text drafting and
language editing. The authors reviewed the final wording and remain responsible
for all claims and reported content. The use of Gemini, GPT-5.4, and Claude
Opus 4.6 as experimental annotation instruments is documented separately in
the methods and judge-audit sections.

\end{document}